\documentclass{article}

\PassOptionsToPackage{table}{xcolor}

\usepackage{iclr2027_conference,times}
\iclrfinalcopy

\usepackage{url}

\usepackage{graphicx}
\usepackage{wrapfig}
\usepackage{amsmath}
\usepackage{amsfonts}
\usepackage{amssymb}
\usepackage{booktabs}
\usepackage{multirow}
\usepackage{float}
\usepackage{amsthm}
\usepackage{algorithm}
\usepackage{algpseudocode}
\usepackage{capt-of}
\usepackage{hyperref}
\hypersetup{colorlinks=true,linkcolor=[rgb]{0.1,0.25,0.55},citecolor=[rgb]{0.1,0.25,0.55},urlcolor=[rgb]{0.1,0.25,0.55}}
\newtheorem{proposition}{Proposition}
\usepackage{xcolor}
\definecolor{xours}{gray}{0.92}  %

\title{XPFN: Learning Zero-Shot Tabular\\
Prediction and Explanation from\\
Prior-Sampled Response Functions}

\author{Rui Deng\textsuperscript{1}, Ziqi Li\textsuperscript{2,3}\thanks{Corresponding authors.} \ \& Mingshu Wang\textsuperscript{1}\footnotemark[1] \\
\textsuperscript{1}School of Geographical and Earth Sciences, University of Glasgow, Glasgow, United Kingdom \\
\textsuperscript{2}Department of Geography, Florida State University, Tallahassee, FL, USA \\
\textsuperscript{3}Spatial Data Science Center, Florida State University, Tallahassee, FL, USA \\
\texttt{rui.deng@glasgow.ac.uk}, \texttt{ziqi.li@fsu.edu}, \texttt{mingshu.wang@glasgow.ac.uk}}

\begin{document}

\maketitle
\lhead{Preprint}

\begin{abstract}
Tabular foundation models (TFMs) make predictions in a single forward pass, but explaining these predictions still relies largely on expensive post-hoc attribution. Extending the prior-data fitted network (PFN) paradigm from prediction to explanation is a promising alternative, as it would let a TFM itself act as a cross-task Shapley estimator. However, the cost and error of generating attribution supervision have kept such models far below the pretraining scale of TFMs. We introduce XPFN, a TFM that produces zero-shot regression predictions together with their Shapley attributions in one forward pass. Our key design is to \textbf{draw attribution supervision from the prior itself}. A structural causal model generates the feature columns and a prior-sampled response function generates the target, so \textbf{the function that defines each synthetic task can be queried under any feature coalition}. This yields exact coalition labels without fitting a surrogate model or re-evaluating the TFM. On 40 real datasets, XPFN's direct attributions agree with the Shapley values of its own predictions (\(r=0.91\)), and its predictions are competitive with tuned tree ensembles such as XGBoost and CatBoost. Its explanations are up to 88\(\times\) faster than TreeSHAP on XGBoost and over 1{,}500\(\times\) faster than KernelSHAP on TabPFN-v3 and TabICLv2. Controlled ablations further show that our decoupled prior delivers more accurate and cheaper supervision labels than existing methods, which enables efficient pretraining of XPFN on 11 million synthetic tabular tasks. Code and model weights are available at \url{https://github.com/ruid7181/xpfn}.
\end{abstract}

\section{Introduction}

Tabular foundation models (TFMs) have reshaped tabular modelling by enabling a single
pretrained model to predict on unseen tasks via in-context learning (ICL),
without any task-specific fitting \citep{hollmann2025tabpfn, qu2026tabiclv2}. Prediction alone, however, is rarely sufficient. In
domains such as finance, medicine and scientific discovery, feature attributions
are needed to interpret individual predictions, validate model behaviour and
support downstream decisions
\citep{fonseca2026explainerpfn,rundel2024interpretable}. While TFMs consolidate
prediction across tasks into one pretrained model, their outputs are still
explained mostly with post-hoc methods such as SHAP \citep{lundberg2017unified},
which is expensive because model-agnostic implementations re-evaluate the TFM
over many feature coalitions for every prediction. This raises a natural
question: can a single TFM produce both prediction and explanation in one
forward pass?

Existing work improves SHAP efficiency through approximation or amortization.
KernelSHAP \citep{lundberg2017unified,covert2021improving} and TabPFN-specific
adaptations \citep{rundel2024interpretable} reduce TFM explanation costs, and
TFMs have also been used to estimate the conditional expectations required by
SHAP \citep{olsen2026computing}. These methods, however, still run separately
for each explained instance
\citep{lundberg2017unified,lundberg2020local,rundel2024interpretable}. Amortized
methods instead move this computation into training. FastSHAP learns an
attribution estimator from the coalition-specific outputs of a fixed predictor,
which makes explanation cheap at inference \citep{jethani2022fastshap}, and
ViaSHAP learns prediction and attribution jointly on each dataset
\citep{alkhatib2025prediction}. Recent work extends this idea to cross-task pretraining. ExplainerPFN estimates Shapley
attributions on unseen tables, and ShapPFN jointly predicts targets and feature
attributions \citep{fonseca2026explainerpfn,sena2026realtime}.

\begin{wrapfigure}{r}{0.50\textwidth}
    \centering
    \includegraphics[width=\linewidth]{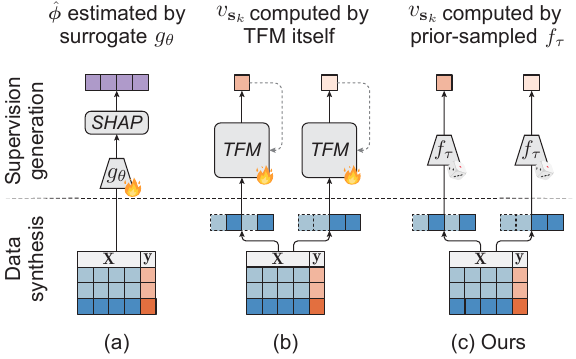}
    \caption{Different supervision paradigms. (a) SHAP values of a fitted
    surrogate \(g_\theta\). (b) Repeated evaluation of the TFM
    itself on masked inputs. (c) Query the response function
    \(f_\tau\) that generated the targets (XPFN).}
    \label{fig:supervision_paradigms}
\end{wrapfigure}

To our knowledge, no such model has been pretrained at the scale of established
TFMs, so how well zero-shot explanation generalizes across diverse tasks remains
open. The main bottleneck is the cost of generating reliable attribution
supervision, which takes one of two expensive routes
(Figure~\ref{fig:supervision_paradigms}(a,b)). ExplainerPFN \citep{fonseca2026explainerpfn} fits a task-specific
base predictor, such as an MLP, and explains it to obtain Shapley-value labels,
which costs a model fit plus a SHAP computation per task and introduces error
wherever the fitted predictor misses the synthetic task. ShapPFN \citep{sena2026realtime} evaluates the
TFM itself on masked inputs by Monte Carlo sampling, which costs a forward pass
per sampled coalition. In both cases, this cost limits the scale and diversity of
explanation pretraining.

We remove this bottleneck by drawing attribution supervision directly from the
prior-data process (Figure~\ref{fig:supervision_paradigms}(c)) \citep{hollmann2025tabpfn}. A prior-data
fitted network (PFN) is trained on carefully designed priors, so the prior
can supply not only the data of each task but also the answers to attribution
queries about it, if it keeps the function that generated the target. A
structural causal model (SCM) prior generates the feature columns of each
synthetic table, while a lightweight response function sampled from a separate
prior over functions generates the target column. The response function
requires no fitting and is, by construction, the deterministic regression
function of the synthetic task. \textbf{It can therefore be evaluated directly
under feature coalitions}, providing exact coalition labels at an extra cost of
11.2\% per pretraining step (Figure~\ref{fig:training-cost}). On this basis, we propose XPFN, a natively explainable tabular PFN for regression
that produces a base value and per-feature attributions in a single forward
pass, with their additive sum reconstructing the prediction.

Our contributions are three-fold:

\begin{itemize}
    \item We propose a decoupled prior whose sampled response function generates
    the target of each synthetic task and supplies exact coalition labels, a new and efficient source of supervision for tabular feature attribution.
    \item We introduce XPFN, a TFM that produces predictions and Shapley feature
    attributions in one forward pass, and show that its training objective is
    minimized by the Shapley values up to a shift shared by all features.
    \item We scale the pretraining of XPFN to 11 million tasks, against 256k for ShapPFN, and provide systematic evaluation of its performance against previous paradigms.
\end{itemize}

\section{Background and Related Work}

\subsection{Shapley-Based Feature Attribution and Amortized Estimation}
\label{sec:shapley-background}

For a tabular task with feature set \(\mathcal{F}=\{1,\ldots,M\}\), predictor
\(f\), and an instance \(\mathbf{x}\), let \(v_{\mathbf{x}}(S)\) denote the expected
predictor output associated with a feature coalition \(S\subseteq\mathcal{F}\).
Features in \(S\) retain their values in \(\mathbf{x}\), while the remaining
features are considered unobserved. The Shapley value of feature \(m\) is then
defined as its average marginal contribution across all possible coalitions:

\begin{equation}
    \phi_m(v_{\mathbf{x}})
    =\sum_{S\subseteq\mathcal{F}\setminus\{m\}}
    \frac{|S|!(M-|S|-1)!}{M!}
    \left[v_{\mathbf{x}}(S\cup\{m\})-v_{\mathbf{x}}(S)\right].
    \label{eq:shapley_definition}
\end{equation}

The resulting Shapley values satisfy the efficiency property
\(\sum_{m=1}^{M}\phi_m(v_{\mathbf{x}})
=v_{\mathbf{x}}(\mathcal{F})-v_{\mathbf{x}}(\emptyset)\)
\citep{shapley1953value,lundberg2017unified}. Here,
\(v_{\mathbf{x}}(\emptyset)\) is the expected output when no feature value is
retained from \(\mathbf{x}\). The definition of \(v_{\mathbf{x}}(S)\) determines
how the unobserved features are handled. Conditional attribution draws the
excluded features from their conditional distribution given \(\mathbf{x}_S\),
thereby preserving dependencies between the included and excluded features.
Interventional attribution instead draws the excluded features from an
unconditional background distribution, independently of \(\mathbf{x}_S\)
\citep{sundararajan2020many,janzing2020feature,chen2020true,covert2021explaining}.

Exact Shapley computation requires coalition values for all \(2^M\) feature
subsets and becomes costly when evaluating \(f\) is expensive. KernelSHAP
approximates Shapley values through weighted regression over a limited number of
sampled coalitions. TreeSHAP instead exploits the structure of tree ensembles to
compute attributions efficiently
\citep{lundberg2017unified,covert2021improving,lundberg2020local}. Rather than
approximating each explanation independently, learned estimators amortize
post-hoc computation through training \citep{wang2021shapley,covert2023learning}.
FastSHAP and InstaSHAP train attribution estimators from coalition-specific
outputs of a fixed predictor, enabling low-cost explanations at inference
\citep{jethani2022fastshap,enouen2025instashap}. Stochastic amortization further reduces supervision
cost by using noisy labels from low-budget Shapley estimators
\citep{covert2024stochastic}. ViaSHAP jointly learns prediction and attribution
through Shapley-value regression, but is trained on each dataset separately
\citep{alkhatib2025prediction}. XPFN is an amortized
estimator, but pretrained across tasks rather than trained for one predictor.

\subsection{Tabular Foundation Models}

PFN-style TFMs are pretrained on synthetic datasets sampled from a prior. At inference, a labelled context set is provided to the
pretrained model, which performs ICL to predict the targets of unlabelled query
rows \citep{muller2022transformers}. The TabPFN series targets
predictive performance and task coverage, and TabPFN-v3 improves
scalability and efficiency
\citep{hollmann2025tabpfn,grinsztajn2026tabpfn3technicalreport}. TabICL and TabICLv2 redesign the
architecture to support larger tables \citep{qu2025tabicl,qu2026tabiclv2},
LimiX uses masked joint-distribution modelling to support multiple
structured-data tasks \citep{zhang2025limix}, and retrieval or routing methods
give each query a local context \citep{thomas2024retrieval,xu2025mixture}. As is common for TFMs, we
refer to this inference as \emph{zero-shot}, since no parameters are updated on the task
and the context carries no attribution examples.

SCM priors capture feature dependencies, while
mixed-prior methods such as Mitra \citep{zhang2025mitra} combine complementary
task families. These priors are built for predictive
pretraining and need not expose a
task-level response function that can be evaluated under arbitrary feature
coalitions, which attribution supervision requires. Do-PFN, in contrast, trains
on interventional outcomes queried from its SCM prior \citep{robertson2025dopfn}.

\subsection{Explaining Tabular Foundation Models}
\label{sec:explaining-tfms}

Applying post-hoc explanations to a TFM typically requires repeated model
evaluations over feature coalitions. TabPFN-specific adaptations and
context-caching strategies reduce this cost by reusing representations across
perturbed inputs
\citep{rundel2024interpretable,grinsztajn2026tabpfn3technicalreport}. TFMs have
also been used as in-context regressors to estimate the expected predictor
output conditional on the observed features in each coalition
\citep{olsen2026computing}, which avoids a conditional model per coalition but
still needs repeated TFM evaluations.

Recent work amortizes this inference-time computation through cross-task
pretraining. ExplainerPFN fits and explains a base predictor, such as an MLP,
for each synthetic task. The resulting attributions are then used to train a TFM
for zero-shot Shapley estimation \citep{fonseca2026explainerpfn}. This process is
costly to scale, and the errors of the fitted base predictor enter the
attribution labels (Section~\ref{sec:ablation}). ShapPFN instead integrates prediction and
attribution within a TFM, but constructs its coalition targets through repeated
Monte Carlo evaluations of the TFM itself \citep{sena2026realtime}. Both target
classification: ShapPFN is pretrained on binary tasks with 2--5 features and at
most 200 rows and applied one-vs-all to multi-class tasks, and ExplainerPFN is
pretrained on tasks with a binary target. XPFN retains the joint output of ShapPFN
but obtains its coalition labels from the response function of each
synthetic task (Appendix~\ref{app:compare}). GAMformer instead outputs an additive
model in context, whose shape functions serve as the explanation
\citep{mueller2024gamformer}.

\section{The XPFN Framework}

\begin{figure}[t]
    \centering
    \includegraphics[width=\linewidth]{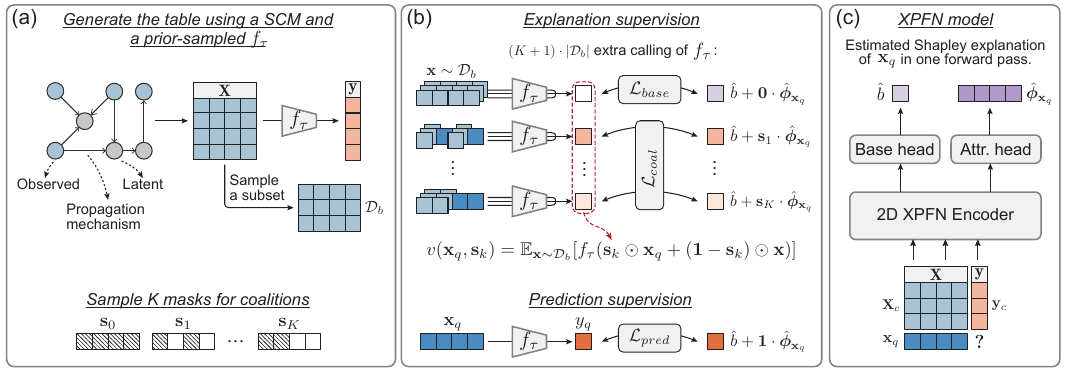}
    \caption{XPFN pretraining. (a) An SCM generates the features and a
    prior-sampled response function \(f_\tau\) the targets, respectively. (b) \(f_\tau\)
    under the empty, sampled and full masks gives the base-value, coalition and
    prediction targets. (c) XPFN returns a base value and per-feature attributions
    for all query rows in one forward pass.}
    \label{fig:xpfn_workflow}
    \label{fig:prior_data}
    \label{fig:xpfn_architecture}
\end{figure}

This section introduces the problem, prior, objective and architecture of XPFN
(Figure~\ref{fig:xpfn_workflow}).

\subsection{Problem Formulation}

We first cast conventional supervised tabular regression with explanation as a
two-stage problem. Let
\(\mathcal{D}_{c}=\{(\mathbf{x}_{i},y_{i})\}_{i=1}^{N_{c}}\) denote a labelled
context set, where each row (sample) contains \(M\) numerical or categorical
features indexed by \(\mathcal{F}=\{1,\ldots,M\}\). The \(N_q\) query rows
\(\mathbf{x}_{q,1},\ldots,\mathbf{x}_{q,N_q}\) to be predicted and explained are
stacked as
\(\mathbf{X}_{q}=[\mathbf{x}_{q,1}^{\top};\ldots;\mathbf{x}_{q,N_q}^{\top}]\), and
\(\mathbf{x}_q\) denotes any one of them. In the first stage, a task-specific
predictor \(f_{\theta}\) is fitted on \(\mathcal{D}_{c}\). In the second, an
explanation method such as KernelSHAP or FastSHAP is configured or trained to
estimate the feature attributions of the predictions of \(f_\theta\) on
\(\mathbf{X}_q\), which requires model-specific computation and often repeated
evaluations.

We instead train a single TFM \(g_\omega\) that maps \(\mathcal{D}_{c}\) and
\(\mathbf{X}_{q}\) directly to a base value \(\hat b\in\mathbb{R}\) and
per-feature Shapley attributions
\(\hat{\boldsymbol{\Phi}}_q\in\mathbb{R}^{N_q\times M}\):
\begin{equation}
    (\hat b,\hat{\boldsymbol{\Phi}}_{q})
    =g_{\omega}(\mathcal{D}_{c},\mathbf{X}_{q}).
    \label{eq:xpfn_output}
\end{equation}
Following the efficiency property (Section~\ref{sec:shapley-background}), the
predictions are reconstructed as
\begin{equation}
    \hat{\mathbf{y}}_{q}
    =\hat b\mathbf{1}_{N_q}
    +\hat{\boldsymbol{\Phi}}_{q}\mathbf{1}_{M},
    \label{eq:xpfn_regression}
\end{equation}
where \(\mathbf{1}_{d}\) denotes a \(d\)-dimensional all-ones vector. The base
value is shared across query rows and estimates the expected response over the
empirical distribution of the context rows.

\subsection{Decoupled Prior-Data Generation}

Training a TFM to estimate feature attributions requires a prior that
generates both prediction and attribution supervision. Conventional SCM priors
generate feature and target columns from sampled directed acyclic graphs (DAGs).
They suit predictive pretraining, but the target also depends on latent nodes
and noise, so they do not in general expose a deterministic function of the
observed features that can be evaluated under the feature coalitions required
for Shapley values. Attribution supervision must then be obtained from fitted
surrogates or from repeated evaluations of the TFM itself
(Section~\ref{sec:explaining-tfms}). We instead decouple feature and target
generation into an SCM prior and a prior-sampled, training-free response
function \(f_\tau\) (Figure~\ref{fig:xpfn_workflow}(a)).

\paragraph{SCM prior.}
Following the SCM design of TabICLv2 \citep{qu2026tabiclv2}, we use an SCM prior
to generate the feature columns \(\mathbf{X}\) of each pretraining table. At the
core of the SCM is a DAG \(\mathcal{G}=(\mathcal{N},\mathcal{E})\), where each
node \(n\in\mathcal{N}\) contains a multi-dimensional state and each directed
edge specifies a propagation mechanism between two nodes. We sample a DAG and
its edge-wise mechanisms, initialize root states from sampled source
distributions, and propagate them through the graph. For nodes with multiple
parents, parent states are either processed jointly after concatenation or
separately before aggregation. Features are then collected from a
subset of the nodes, transformed, and augmented with independently sampled noise
columns, whose indices form \(\mathcal{F}_{\mathrm{noise}}\subseteq\mathcal{F}\).

\paragraph{Response function prior.}
Once the features have been generated, we sample a deterministic response
function \(f_{\tau}\) from a separate prior over functions to generate the
target column. A subset \(E\subseteq\mathcal{F}_{\mathrm{noise}}\) of the noise
columns is first excluded, and \(f_\tau\) selects its active features
\(A\subseteq\mathcal{F}\setminus E\), which may include both SCM-derived and
noise columns. Since \(f_\tau\) never reads a feature outside \(A\), such a
feature, in particular every feature in \(E\), leaves every coalition value
unchanged and is a null player with zero Shapley value. Each task therefore
contains features whose attribution is known to be zero. We use either a single sampled
response function or an ensemble of several to increase diversity. The prior
covers common lightweight tabular predictors, including multilayer perceptrons,
random forests and boosted trees, all randomly parameterized rather than fitted
and hence training-free. Appendix~\ref{app:prior} gives the settings of both
priors.

\textbf{Since \(f_\tau\) is the regression function of the synthetic task, it can be
evaluated directly under feature coalitions.} Following interventional Shapley
attribution \citep{lundberg2017unified,sundararajan2020many,covert2021explaining},
we represent a coalition by a binary mask \(\mathbf{s}\in\{0,1\}^{M}\), with
\(s_m=1\) if feature \(m\) keeps its value, and define for a query
\(\mathbf{x}_q\)
\begin{equation}
    v_{\tau}(\mathbf{x}_q,\mathbf{s})
    =\mathbb{E}_{\mathbf{x}\sim\mathcal{D}_b}
    \left[
    f_{\tau}\!\left(
    \mathbf{s}\odot\mathbf{x}_q+
    (\mathbf{1}-\mathbf{s})\odot\mathbf{x}
    \right)
    \right],
    \label{eq:response_value_function}
\end{equation}
where \(\odot\) denotes element-wise multiplication and \(\mathbf{x}\) is drawn
uniformly from a background set \(\mathcal{D}_b\) of context feature rows. During
pretraining, \(\mathcal{D}_b\) is a random subset of the context rows. In
evaluation, reference attributions and post-hoc baselines use the first 64
context rows. XPFN itself takes no background input, and its implicit background is
the context. Section~\ref{sec:ablation} compares these coalition values with
those of a fitted surrogate.

\subsection{Training Objective}

As shown in Figure~\ref{fig:xpfn_workflow}(b), we adopt a FastSHAP-style
coalition objective for Shapley attribution. For each
query \(\mathbf{x}_q\), we draw \(K\) masks \(\{\mathbf{s}_k\}_{k=1}^{K}\) from
the Shapley-kernel distribution \citep{jethani2022fastshap}:
\begin{equation}
    p_{\mathrm{Sh}}(\mathbf{s})
    \propto
    \frac{M-1}{
    \binom{M}{|\mathbf{s}|}
    |\mathbf{s}|(M-|\mathbf{s}|)
    },
    \qquad 0<|\mathbf{s}|<M,
    \label{eq:shapley_kernel_distribution}
\end{equation}
where \(|\mathbf{s}|=\sum_{m=1}^{M}s_m\). Writing
\(\hat{\boldsymbol{\phi}}_q\in\mathbb{R}^{M}\) for the row of
\(\hat{\boldsymbol{\Phi}}_q\) that belongs to \(\mathbf{x}_q\) and
\(\mathbb{E}_q\) for the average over the query rows of a task (the average over
tasks is implicit), the coalition loss is
\begin{equation}
    \mathcal{L}_{\mathrm{coal}}
    =\mathbb{E}_{q}\!\left[
    \frac{1}{K}\sum_{k=1}^{K}
    \left(
    \hat b+\mathbf{s}_{k}^{\top}\hat{\boldsymbol{\phi}}_{q}
    -v_{\tau}(\mathbf{x}_q,\mathbf{s}_{k})
    \right)^2
    \right].
\end{equation}
Because the masks are sampled from \(p_{\mathrm{Sh}}\), the average over masks is an
unbiased estimate of the Shapley-kernel-weighted regression loss.
The base-value loss is
\begin{equation}
    \mathcal{L}_{\mathrm{base}}
    =\mathbb{E}_{q}\!\left[
    \left(
    \hat b-v_{\tau}(\mathbf{x}_q,\mathbf{0})
    \right)^2
    \right].
\end{equation}
Following Equation~\ref{eq:xpfn_regression}, the prediction loss is
\begin{equation}
    \mathcal{L}_{\mathrm{pred}}
    =\mathbb{E}_{q}\!\left[
    \left(
    \hat b+\mathbf{1}^{\top}\hat{\boldsymbol{\phi}}_{q}-y_q
    \right)^2
    \right],
\end{equation}
where \(y_q=f_\tau(\mathbf{x}_q)=v_\tau(\mathbf{x}_q,\mathbf{1})\) is the
noise-free target of \(\mathbf{x}_q\). The total objective is
\begin{equation}
    \mathcal{L}
    =\mathcal{L}_{\mathrm{base}}
    +\lambda\mathcal{L}_{\mathrm{coal}}
    +(2-\lambda)\mathcal{L}_{\mathrm{pred}},
    \label{eq:total_objective}
\end{equation}
where \(\lambda\in[0,2]\) balances coalition reconstruction and prediction.
In Figure~\ref{fig:xpfn_workflow}(b), the empty mask \(\mathbf{s}_0=\mathbf{0}\)
gives the target of the base value, the \(K\) sampled masks give the coalition
term, and the full mask \(\mathbf{1}\) gives the prediction term. For any
\(\lambda\in(0,2]\), \textbf{the minimizer of this objective in expectation over the
masks gives the Shapley values of each query up to a shift shared by all
features} (Proposition~\ref{prop:optimum}, Appendix~\ref{app:theory}).

\subsection{XPFN Architecture}
\label{sec:architecture}

To demonstrate the effect of the decoupled prior, we adopt an encoder-only 2D
Transformer architecture similar to TabPFN-v2 \citep{hollmann2025tabpfn}. Numerical features of all rows are
standardized with the mean and standard deviation of \(\mathcal{D}_c\). Each
standardized numerical cell is mapped through a learned linear projector,
whereas categorical features are mapped to shared learned embeddings. A random
identifier vector is attached to each column so that the model can distinguish
columns. The identifiers are redrawn for every pretraining task and fixed at
evaluation. The cell embeddings are processed by 2D Transformer blocks that
alternate attention across features and across rows, with residual connections
and LayerNorm.

We replace TabPFN's binned bar-distribution output with a point-valued base head
and an attribution head. As illustrated in Figure~\ref{fig:xpfn_workflow}(c),
the pooled context representation is passed through an MLP to estimate the base
value \(\hat b\), and the query feature representations are decoded by the
attribution head into \(\hat{\boldsymbol{\Phi}}_q\in\mathbb{R}^{N_q\times M}\).
All targets, and in pretraining also the coalition values, are standardized with
the mean \(\mu_c\) and standard deviation \(\sigma_c\) of the context labels,
and the outputs are mapped back as \(\hat b\leftarrow\mu_c+\sigma_c\hat b\) and
\(\hat{\boldsymbol{\Phi}}_q\leftarrow\sigma_c\hat{\boldsymbol{\Phi}}_q\). The
shift \(\mu_c\) is common to all coalition values and cancels in every marginal
contribution, so it enters only the base value, and
Equation~\ref{eq:xpfn_regression} holds on the original scale.

\section{Experiments}
\label{sec:experiments}

In this section, we evaluate the prediction and attribution of XPFN on a
synthetic explainable AI (XAI) benchmark with exact Shapley values, where we also
separate the error of the explainer from that of the predictor
(Section~\ref{sec:xai-bench}), and on real-world datasets, where we test whether its
attributions agree with the Shapley values of its own predictions and of external
models (Section~\ref{sec:real}). We then report its pretraining and inference cost
(Section~\ref{sec:efficiency}) and ablate the supervision paradigm,
the response function prior and the training objective, including whether the
attribution objective reduces predictive accuracy (Section~\ref{sec:ablation}).

\subsection{Experimental Setup}

\paragraph{Training.}
Our main model, XPFN-10M, contains 16 2D Transformer blocks with about 10 million
parameters and is pretrained on 11 million synthetic tasks. The ablation studies use
smaller 10-block variants pretrained from scratch, namely XPFN-5.2M on 3.5 million tasks for the investigation of different
prior designs and training objectives, and XPFN-6.2M on 720k tasks for the
supervision-paradigm studies, a budget at which all three supervision paradigms can be
trained on the same task sequence. Appendix~\ref{app:details} gives the details.

\paragraph{Benchmarks.}
\textbf{XAI-Bench} \citep{liu2021synthetic} provides tasks with six known
data-generating functions and feature correlations
\(\rho\in\{0,0.5,0.9\}\). Each experiment is repeated with three random seeds, on 512 context and 128 query rows. We use the 5- and 10-feature settings (54 tasks each), where all \(2^M\) coalitions
can be computed for exact Shapley values.
\textbf{Real-40} comprises 40 public regression datasets, 25 of them from
OpenML \citep{vanschoren2014openml}, with 144--53{,}940 rows and 2--47 features
(see Appendix~\ref{app:real40} for details). Each dataset is randomly split three times into
70\% training and 30\% test rows, in which 128 test rows are used as query rows for explanation.
\textbf{Prior-500} consists of 500 tasks separately drawn from our decoupled prior
(each with 64--2,048 rows and 3--10 features), whose exact Shapley values are computed from the response function. We use it to compare coalition labels and supervision paradigms along pretraining.

\paragraph{Baselines.}
We compare XPFN with baseline models covering wide families of tabular machine learning, including Random Forest (\textbf{RF}) \citep{breiman2001random},
\textbf{XGBoost} \citep{chen2016xgboost}, \textbf{LightGBM} \citep{ke2017lightgbm},
\textbf{CatBoost} \citep{prokhorenkova2018catboost}, an \textbf{MLP},
\textbf{FT-Transformer} \citep{gorishniy2021revisiting},
\textbf{TabPFN-v2} \citep{hollmann2025tabpfn}, \textbf{TabPFN-v3} \citep{grinsztajn2026tabpfn3technicalreport}
and \textbf{TabICLv2} \citep{qu2026tabiclv2}. All models are fitted on the same training splits for fair comparison. On Real-40, all tree models are tuned over 50
hyperparameter candidates by three-fold cross-validation. MLP and
FT-Transformer use fixed default configurations with early stopping on 20\% of
the fitting rows. The three TFMs use a single estimator, since
KernelSHAP needs numerous forward passes per explanation and an ensemble would multiply this cost by the number of its members. Tree models are explained by interventional TreeSHAP and the other
baselines by KernelSHAP for efficiency \citep{lundberg2017unified,rundel2024interpretable}.

\paragraph{Reference attributions and metrics.}
Since ground-truth attributions are rarely available, we score the estimated attributions against reference Shapley values
\citep{fonseca2026explainerpfn,sena2026realtime}. On XAI-Bench, the reference is the exact Shapley values of the
data-generating function, so the score also reflects the explained predictor's
own error. On Real-40, where no ground truth exists, the reference is the
Shapley values of the explained predictor itself (\emph{self-fidelity}). We report \(R^2\) for prediction, and for attribution the
\textbf{Pearson correlation \(r\)} between a query's \(M\) attributions and the
reference, averaged over queries, and the \textbf{NRMSE}
(Appendix~\ref{app:details}). The ablation
tables also report \textbf{Spearman} and \textbf{Cosine}
\citep{liu2021synthetic,sena2026realtime}.

\subsection{Evaluation on a Synthetic Benchmark}
\label{sec:xai-bench}

\begin{table}[t]
\caption{XAI-Bench prediction and attribution against the exact Shapley values from the generating function. We further present XPFN against the exact Shapley values of its own predictions in the last row to isolate the error of its attribution output.}
\label{tab:xai-bench-comparison}
\begin{center}
\small
\setlength{\tabcolsep}{4pt}
\begin{tabular}{lcccccc}
\toprule
& \multicolumn{3}{c}{5 features} & \multicolumn{3}{c}{10 features} \\
\cmidrule(lr){2-4}\cmidrule(l){5-7}
Method
& \(R^2\) \(\uparrow\) & Pearson \(r\) \(\uparrow\) & NRMSE \(\downarrow\)
& \(R^2\) \(\uparrow\) & Pearson \(r\) \(\uparrow\) & NRMSE \(\downarrow\) \\
\midrule
RF + TreeSHAP
& 0.965 & 0.925 & 0.310
& 0.940 & 0.860 & 0.384 \\
XGBoost + TreeSHAP
& 0.973 & \textbf{0.975} & 0.195
& 0.951 & 0.943 & 0.272 \\
LightGBM + TreeSHAP
& 0.948 & 0.950 & 0.277
& 0.943 & 0.907 & 0.336 \\
CatBoost + TreeSHAP
& 0.968 & 0.948 & 0.327
& 0.952 & 0.907 & 0.385 \\
\midrule
MLP + KernelSHAP
& 0.938 & 0.929 & 0.291
& 0.906 & 0.871 & 0.384 \\
FT-Transformer + KernelSHAP
& 0.951 & 0.953 & 0.285
& 0.941 & 0.879 & 0.339 \\
\midrule
TabPFN-v2 + KernelSHAP & 0.931 & 0.949 & 0.244 & 0.944 & 0.945 & 0.245 \\
TabPFN-v3 + KernelSHAP
& \textbf{0.994} & 0.970 & \textbf{0.141}
& \textbf{0.988} & \underline{0.957} & \textbf{0.198} \\
TabICLv2 + KernelSHAP
& 0.988 & 0.954 & \underline{0.177}
& 0.976 & 0.940 & 0.221 \\
\midrule
\rowcolor{xours}XPFN-10M
& \underline{0.992} & \underline{0.973} & 0.181
& \underline{0.984} & \textbf{0.971} & \underline{0.215} \\
\quad vs.\ own exact Shapley & -- & 0.978 & 0.149 & -- & 0.980 & 0.155 \\
\bottomrule
\end{tabular}
\end{center}
\end{table}

We first evaluate XPFN on XAI-Bench, whose data-generating functions are known in
closed form \citep{liu2021synthetic} (Table~\ref{tab:xai-bench-comparison}). Across all methods,
TabPFN-v3, explained with KernelSHAP, and our XPFN are the strongest overall in prediction and
attribution. At ten features XPFN ranks second in
\(R^2\), while it scores \(0.971\) in Pearson correlation, above the \(0.957\)
of TabPFN-v3, and its NRMSE of \(0.215\) is second only to TabPFN-v3.
Across two different dimensionalities, XPFN remains stable in performance compared to many baseline models (such as XGBoost and FT-Transformer), indicating strong zero-shot tabular prediction and attribution ability via large-scale pretraining. Note that XPFN achieves this from one
forward pass of milliseconds per task.

Since the reference is the exact Shapley values of the generating function, these
scores mix the error of the predictor with that of the explainer. The last row of
Table~\ref{tab:xai-bench-comparison} separates the two by scoring XPFN's direct
attributions against the exact Shapley values of its own predictions, computed over
all coalitions. The direct attributions agree with these values at \(r=0.978\) and
\(0.980\) for 5 and 10 features, which reflects the error of the explainer, while these
values agree with the ground truth at \(r=0.987\) and \(0.985\), which reflects the
error of the predictor. As the feature correlation grows to 0.9 or the context
shrinks to 64 rows, the former stays between \(0.975\) and \(0.990\), while
the latter falls to \(0.972\) and \(0.926\), so the loss in harder settings comes
mainly from the predictor (Appendix~\ref{app:own-exact}).

\subsection{Real-World Tasks}
\label{sec:real}

\begin{table}[t]
\begin{minipage}[t]{0.35\linewidth}
\caption{Prediction results on Real-40 datasets, in terms of \(R^2\).}
\label{tab:real-prediction}
\centering
\small
\setlength{\tabcolsep}{4pt}
\begin{tabular}{lcc}
\toprule
Model & Capped & Full \\
\midrule
RF             & 0.673 & 0.756 \\
XGBoost        & 0.687 & 0.765 \\
LightGBM       & 0.688 & 0.763 \\ %
CatBoost       & 0.703 & 0.773 \\
\midrule
MLP            & 0.675 & 0.752 \\ %
FT-Transformer & 0.669 & 0.752 \\ %
\midrule
TabPFN-v2 & 0.710 & 0.763 \\
TabPFN-v3      & \underline{0.740} & \textbf{0.796} \\
TabICLv2       & \textbf{0.741} & \underline{0.792} \\ %
\midrule
\rowcolor{xours}XPFN-10M      & 0.717 & 0.772 \\
\bottomrule
\end{tabular}
\end{minipage}\hfill
\begin{minipage}[t]{0.62\linewidth}
\caption{Attribution fidelity on Real-40. Each row tests XPFN against the Shapley values of one predictor. The last row tests XPFN against the Shapley values of its own predictions.}
\label{tab:real-shap-evaluation}
\centering
\resizebox{\linewidth}{!}{%
\begin{tabular}{lccc}
\toprule
Explained predictor & Fit \(R^2\) \(\uparrow\) & Pearson \(r\) \(\uparrow\) &
NRMSE \(\downarrow\) \\
\midrule
RF                       & 0.937 & 0.856 & 0.479 \\
XGBoost                  & 0.947 & 0.872 & 0.420 \\
LightGBM                 & 0.955 & 0.877 & 0.409 \\ %
CatBoost                 & 0.947 & 0.873 & 0.442 \\
\midrule
MLP                      & 0.969 & 0.882 & 0.358 \\ %
FT-Transformer           & 0.986 & 0.903 & 0.347 \\ %
\midrule
TabPFN-v2 & 0.976 & 0.880 & 0.375 \\
TabPFN-v3                & 0.968 & 0.864 & 0.427 \\
TabICLv2 & 0.972 & 0.868 & 0.427 \\
\midrule
\rowcolor{xours}XPFN-10M (own predictions) & -- & 0.913 & 0.259 \\
\bottomrule
\end{tabular}}
\end{minipage}
\end{table}

\paragraph{Predictive performance.}
We first compare the predictive accuracy of XPFN with the baselines on real-world
datasets (Table~\ref{tab:real-prediction}). When training splits larger than 2,048 rows, the largest table size seen in pretraining, are subsampled to this context size (marked as Capped), TabICLv2 and
TabPFN-v3 predict best (\(R^2=0.741\) and \(0.740\)), followed by our XPFN
(\(0.717\)), \textbf{stronger than all tuned tree ensembles} (\(0.673\)--\(0.703\)) and
the deep tabular models. When provided with the whole
training split as context (marked as Full in Table~\ref{tab:real-prediction}), XPFN (\(0.772\)) exhibits similar predictive performance to tuned CatBoost (\(0.773\)). Here the supervised models are fitted on all training rows, while our XPFN was pretrained on tables with up to 2,048 rows and therefore gains less from the longer context. TabPFN-v2 has an architecture similar to that of XPFN and reaches \(0.710\) and \(0.763\) in the two settings. XPFN is slightly more accurate in both, and in addition returns the attributions of its predictions in the same forward pass. We further test whether the attribution objective itself reduces accuracy with a controlled comparison in Section~\ref{sec:ablation}.

\paragraph{Self-fidelity.}
We then compare XPFN's direct output attributions with those estimated by applying KernelSHAP to its own
predictions (last row of Table~\ref{tab:real-shap-evaluation}). We observe that these two results reach a
Pearson correlation of \(0.913\), so the direct output closely follows the Shapley values of the model's own predictions on real data. This agreement is higher than for any external predictor in Table~\ref{tab:real-shap-evaluation}, which XPFN first has to fit in context.

\paragraph{Explaining existing black-box models.}
In practice, the model to be explained is often an existing predictor, such as a complex ensembled model or another TFM. Post-hoc explainers then either run heavy computation over feature coalitions, as KernelSHAP does, or require access to the model's internal structure, as TreeSHAP does. \textbf{Using the model's predictions as context targets essentially turns XPFN into an explainer of that model}, which needs only its predictions on the context rows, without access to the model itself. XPFN then returns the Shapley values of its in-context fit of the model. As shown in Table~\ref{tab:real-shap-evaluation}, XPFN imitates the baseline models with fit \(R^2\) of \(0.94\)--\(0.99\) and recovers their Shapley values with \(r=0.856\)--\(0.903\), without any model-specific explainer. Interventional Shapley values also depend on the model's values on coalition-mixed rows, which can lie away from the data when features are dependent, so a close fit on the context rows does not by itself guarantee faithful attributions. Across the 360 model and dataset pairs, the rank correlation between fit \(R^2\) and attribution \(r\) is only \(0.17\) (Appendix~\ref{app:external}).

\subsection{Computational Efficiency}
\label{sec:efficiency}

\begin{figure}[t]
\begin{minipage}[t]{0.44\linewidth}
\centering
\includegraphics[width=\linewidth]{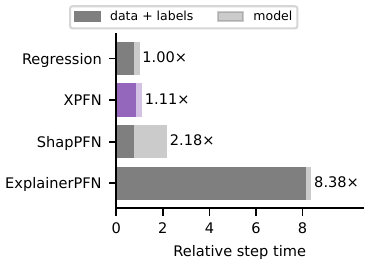}
\caption{Per-step pretraining time relative to regression pretraining. See also Table~\ref{tab:training-efficiency}.}
\label{fig:training-cost}
\end{minipage}\hfill
\begin{minipage}[t]{0.53\linewidth}
\centering
\includegraphics[width=\linewidth]{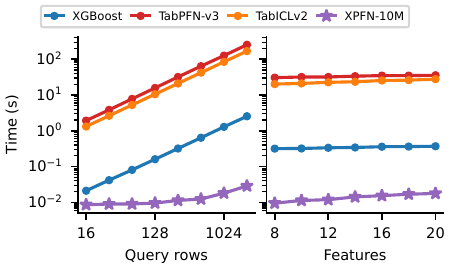}
\caption{Explanation time against query rows (10 features) and features (256
query rows).}
\label{fig:inference-scaling}
\end{minipage}
\end{figure}

\paragraph{Pretraining.}
We first compare the per-step pretraining cost of the three supervision paradigms compared in Figure~\ref{fig:supervision_paradigms}. We implement both alternatives based on the original work \citep{sena2026realtime, fonseca2026explainerpfn} and adapt them to regression. ShapPFN-style labels follow the Monte Carlo scheme of \citet{sena2026realtime}, and ExplainerPFN-style labels follow the official surrogate recipe of \citet{fonseca2026explainerpfn}. Coalition supervision from \(f_\tau\) increases the step time of regression pretraining by \textbf{\(11.2\%\)}, whereas ShapPFN-style supervision needs \(2.18\times\) and ExplainerPFN-style supervision \(8.38\times\) the time (see Figure~\ref{fig:training-cost} and Table~\ref{tab:training-efficiency} for details). Coalition labels drawn from our prior thus add little to the cost of regression pretraining. This cost is paid once by the model developer, and a user then applies the pretrained model to a new table without any parameter update or retraining.

\paragraph{Zero-shot inference.}
One forward pass of XPFN returns the prediction and all attributions, since the
prediction is the base value plus the sum of the attributions. The same network used
as a prediction-only model therefore has the same inference cost, and the two output
heads account for \(3.0\%\) of the parameters. As the number of query rows increases from 16 to
2,048, the explanation time of XPFN-10M grows from \(0.009\) to
\(0.029\) seconds, \(88\times\) faster than XGBoost with TreeSHAP and about
\(5{,}900\times\) and \(8{,}800\times\) faster than TabICLv2 and TabPFN-v3 with
KernelSHAP at 2,048 query rows (Figure~\ref{fig:inference-scaling}). At 20
features the margins remain over \(1{,}500\times\). Note that these baseline times exclude any model fitting and hyperparameter tuning.

\subsection{Ablation Studies}
\label{sec:ablation}

\begin{table}[t]
\begin{minipage}[t]{0.51\linewidth}
\small
\renewcommand{\arraystretch}{1.15}
\vspace{0pt}
\caption{Effect of the response function prior on XPFN-5.2M over Real-40. \textsc{Base} samples only MLP and tree functions and \textsc{Full} all families.}
\label{tab:data-synthesis-self-fidelity}
\vspace{3pt}
\centering
\begin{tabular}{@{}lcccc@{}}
\toprule
Prior
& \(R^2\) \(\uparrow\) &
\(r\) \(\uparrow\) &
Cos.\ \(\uparrow\) &
\(\rho\) \(\uparrow\) \\
\midrule
\textsc{Base}     & 0.623 & 0.834 & 0.847 & 0.628 \\
\textsc{Base-ens} & \underline{0.671} & 0.828 & 0.835 & \underline{0.658} \\
\textsc{Full}     & 0.626 & \textbf{0.846} & \textbf{0.853} & 0.649 \\
\textsc{Full-ens} & \textbf{0.679} & \underline{0.841} & \underline{0.849} & \textbf{0.662} \\
\bottomrule
\end{tabular}
\end{minipage}\hfill
\begin{minipage}[t]{0.46\linewidth}
\centering
\vspace{0pt}
\includegraphics[width=\linewidth]{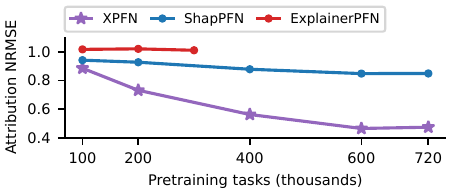}
\vspace{-1.6em}
\captionof{figure}{Attribution NRMSE on Prior-500 along pretraining, by supervision paradigm.}
\label{fig:supervision}
\end{minipage}
\end{table}

\paragraph{Supervision paradigm.}
Here we compare the three supervision paradigms of
Figure~\ref{fig:supervision_paradigms} in three aspects. First, we compare the
labels used for pretraining. On Prior-500, where the response function is known,
Shapley values solved from the exact coalition outputs of \(f_\tau\) reach the
lowest NRMSE of \textbf{\(0.092\)}, whereas the MLP surrogate of ExplainerPFN and
the ShapPFN-style Monte Carlo labels raise it to \(0.380\) and \(0.384\)
(Appendix~\ref{app:label-quality}). Second, we compare the training cost. On the
same 720k-task training experiment, XPFN trains in 50\,h and the ShapPFN
model in 77\,h, while ExplainerPFN had processed 33\% of the tasks after twice
this time (Appendix~\ref{app:supervision}). Finally, we compare the trained
models. Between 100k and 720k tasks (Figure~\ref{fig:supervision}), the
attribution NRMSE of XPFN falls from \(0.89\) to \(0.47\) and
that of the ShapPFN from \(0.94\) to \(0.85\), while ExplainerPFN
remains at \(1.01\)--\(1.02\) up to 300k tasks (Appendix~\ref{app:scale}). We also observe a lower explanation fidelity for ShapPFN than XPFN on Real-40 (\(r=0.64\) vs.\ \(0.88\)), reaffirming the effectiveness of our design.

\paragraph{Response function ($f_\tau$).}
We show in Table~\ref{tab:data-synthesis-self-fidelity} that using the full family of response functions (denoted as \textsc{Full}) improves over a base
prior of MLP and tree families (denoted as \textsc{Base}). In addition, the function ensemble strategy (marked as \textsc{Ens}) further raises
\(R^2\) from \(0.626\) to \(0.679\) at a small cost in Pearson correlation. We therefore choose to use the full prior in XPFN pretraining.

\begin{table}[t]
\caption{Effect of the loss weight \(\lambda\) on XPFN-5.2M over Real-40.}
\small
\centering
\label{tab:loss-weight-self-fidelity}
\centering
\begin{tabular}{@{}ccccc@{}}
\toprule
\multirow{2}{*}{\(\lambda\)} &
\multicolumn{1}{c}{Prediction} &
\multicolumn{3}{c}{Explanation fidelity} \\
\cmidrule(lr){2-2}\cmidrule(lr){3-5}
& \(R^2\) \(\uparrow\) &
Pearson \(r\) \(\uparrow\) &
Cosine \(\uparrow\) &
Spearman \(\rho\) \(\uparrow\) \\
\midrule
0.00 & \underline{0.659} & 0.809 & 0.822 & 0.617 \\
0.50 & \textbf{0.663} & 0.840 & 0.850 & 0.629 \\
0.75 & 0.630 & 0.827 & 0.837 & 0.625 \\
1.00 & 0.612 & 0.839 & 0.845 & 0.640 \\
1.25 & 0.627 & 0.847 & \underline{0.855} & 0.660 \\
1.50 & 0.613 & \underline{0.850} & 0.854 & \underline{0.684} \\
2.00 & 0.601 & \textbf{0.863} & \textbf{0.872} & \textbf{0.713} \\
\bottomrule
\end{tabular}
\end{table}

\paragraph{Loss weight.}
With targets standardized within each task, the three terms of
Equation~\ref{eq:total_objective} share a common scale, and \(\lambda\) moves a fixed
total weight between the coalition and the prediction term. At \(\lambda=2\) the
prediction term is removed, and \(R^2\) falls from \(0.659\) at \(\lambda=0\) to \(0.601\),
while the Pearson correlation rises from \(0.809\) to \(0.863\)
(Table~\ref{tab:loss-weight-self-fidelity}). The trend is not monotone, as
\(\lambda=0.5\) reaches the highest \(R^2\) of \(0.663\) with a higher correlation than
\(\lambda=0\) and \(\lambda=1.25\) is better than \(\lambda=1\) on all four metrics. Each
setting was trained once, and we keep \(\lambda=1\) as our default rather than tune it on
Real-40. Note that \(\lambda=0\) is not a prediction-only model, because all seven models
also keep the base loss and the auxiliary attribution loss. We measure the cost of
attribution separately below.

\paragraph{Cost of the attribution objective.}
To quantify the cost of attribution in prediction, we train a prediction-only
counterpart of XPFN-6.2M, identical except that the attribution losses are removed,
with the same prior, architecture, optimizer, schedule and 720k tasks. It reaches a
median Real-40 \(R^2\) of \(0.646\), against \(0.625\) for the joint model XPFN-6.2M
(Capped setting). Paired by dataset, the prediction-only model is better on 21 of 39
datasets with a median difference of only \(0.002\), and a Wilcoxon signed-rank test
finds no significant difference (\(p=0.57\)). At earlier checkpoints, from 100k to
600k tasks, the joint model was ahead, significantly so at 400k and 600k tasks
(\(p=0.023\) and \(0.031\)). Learning attributions jointly therefore does not
consistently reduce predictive accuracy.

\section{Conclusion and Future Work}

In this paper, we present XPFN, a TFM that returns zero-shot regression predictions and their Shapley attributions in one forward pass. XPFN removes the supervision bottleneck of pretraining amortized attribution at
scale by drawing the supervision directly from a decoupled prior. This prior generates Shapley values with lower error than previous methods and speeds up pretraining.

Pretrained on 11 million tasks, XPFN returns accurate predictions and Shapley
attributions in one forward pass. Experiments on synthetic and real-world benchmarks show that XPFN retains strong predictive performance comparable to tuned gradient-boosted decision trees, recovers high-fidelity Shapley attributions, and substantially reduces pretraining overhead and explanation latency.

XPFN is currently limited to regression and to interventional Shapley values with
the context rows as background. Any value function that can be computed by querying
the response function, such as a single baseline row or a background set chosen
separately from the context, can supply exact labels in the same way, whereas
conditional Shapley values would need conditional samples that our SCM does not
provide in closed form. State-of-the-art TFMs such as TabPFN-v3 and TabICLv2 remain
more accurate predictors overall. Since the attribution objective does not consistently
reduce accuracy (Section~\ref{sec:ablation}), this gap more likely reflects their priors
and pretraining scale. Future work includes extending XPFN to classification tasks and post-training.

\subsection*{Reproducibility statement}
Code and evaluation scripts are released at \url{https://github.com/ruid7181/xpfn}, and the
XPFN-10M weights at \url{https://huggingface.co/ruid3768/xpfn-10m}.

Appendix~\ref{app:prior} specifies the prior, Appendix~\ref{app:details} the
pretraining step (Algorithm~\ref{alg:pretrain}), the baselines and the
evaluation protocol, Appendix~\ref{app:results} the additional results, and
Appendix~\ref{app:theory} the proofs.

\subsection*{AI use statement}
AI coding agents were used to implement and run evaluation and benchmarking
scripts, monitor training runs and aggregate results. Generative AI tools were
also used to assist with manuscript wording, integrating reported results into
the text and tables, and LaTeX
formatting. The authors are responsible for all content of the paper.

\bibliographystyle{iclr2027_conference}
\bibliography{references}

\appendix
\raggedbottom
\section{Synthetic Task Prior}
\label{app:prior}

\paragraph{Features.}
Each task has 64--2,048 rows and 2--50 feature columns. We sample a Cauchy or
hierarchical DAG with equal probability, with 8--24 levels, at most five
parents per node and 2--64 latent coordinates per node \citep{qu2026tabiclv2}. Root inputs are
drawn from continuous, count, binary and categorical source families, and non-root
states are produced by sampled linear, smooth, rule-based, random-basis and
tree-ensemble mechanisms. Rows are independent, drawn from a prototype mixture,
near-duplicates, or placed on a latent manifold. The observed columns are
augmented with redundant copies, transformations, categorical values, missing
values and independently sampled noise columns \citep{hollmann2025tabpfn, qu2026tabiclv2}.

\paragraph{Response function.}
After all feature transformations, a deterministic response function
\(f_\tau\) is drawn: a single function or, with probability 0.5, an ensemble of
two to four experts. Each expert uses a subset of the columns, and the experts
are combined by a weighted, gated or interaction sum. The function families are
linear and smooth functions, rules, random-feature networks, and boosted-tree models, \textbf{all sampled rather than fitted to the task}. Each
noise column is excluded from the candidate columns of \(f_\tau\) with
probability 0.75. Therefore, every column that \(f_\tau\) does not use is a null player by
construction. Because columns are selected individually, correlated columns can
be jointly informative, or only one of them can enter \(f_\tau\). The clean
function defines the query targets and the coalition values. Context labels
receive Gaussian, Student-\(t\), mixture or outlier noise (base probabilities
0.55, 0.20, 0.15 and 0.10).

\paragraph{Queries, background and masks.}
The query fraction is drawn from 0.10--0.35, and the other rows form the context.
The background \(\mathcal{D}_b\) is a uniformly random subset of 24--128 context
rows (fewer if the context is smaller). If \(2^M-2\le 32\) (\(M\le 5\)), all
nonempty, nonfull masks are enumerated and weighted by
\(p_{\mathrm{Sh}}(\mathbf{s})\) in \(\mathcal{L}_{\mathrm{coal}}\) (see Equation~\ref{eq:shapley_kernel_distribution}). Otherwise, an
even number \(K\approx 3M\) of masks, clipped to 16--192, is drawn from
\(p_{\mathrm{Sh}}\) in complementary pairs \citep{jethani2022fastshap}. The
same clean \(f_\tau\) is evaluated for every background-replaced query of a task.
Because \(\mathcal{D}_b\) is a uniformly random subset of the context, the
coalition labels are unbiased estimates of the coalition values with the whole
context as background (Equation~\ref{eq:response_value_function}), which is the
background XPFN uses implicitly.

\section{Training and Evaluation Details}
\label{app:details}

\paragraph{Main model.}
XPFN-10M has 16 Transformer layers with embedding size 192, three attention heads and a
feed-forward width of 768. It is trained with \(\lambda=1\) and without the auxiliary
term on 11 million tasks, 60 per update, with AdamW (learning rate \(6\times10^{-5}\),
weight decay 0.01), a 2,000-update linear warm-up, a constant learning rate up to
9 million tasks and then cosine decay to \(6\times10^{-6}\), in bfloat16 mixed
precision. We evaluate an exponential moving average of the weights with decay 0.998.
Training ran with data parallelism on three
NVIDIA L40S GPUs.

\begin{algorithm}[H]
\caption{One XPFN pretraining step (per task, with tasks batched per update)}
\label{alg:pretrain}
\begin{algorithmic}[1]
\Require model \(g_\omega\), loss weight \(\lambda\), mask-budget rule and
background-size range \([n_{\min},n_{\max}]\) (Appendix~\ref{app:prior})
\State Sample a DAG and its mechanisms from the SCM prior, propagate root states,
collect feature columns, apply transformations and append noise features
\Comment{\(\mathbf{X}\in\mathbb{R}^{N\times M}\)}
\State Sample the excluded set \(E\subseteq\mathcal{F}_{\mathrm{noise}}\), the
active set \(A\subseteq\mathcal{F}\setminus E\) and a response function \(f_\tau\)
(single or ensemble) from the response function prior
\State Split the rows into a context set \(\mathcal{D}_c\) and query rows \(\mathbf{X}_q\)
\State \(y_i\gets f_\tau(\mathbf{x}_i)+\varepsilon_i\) for context rows and
\(y_q\gets f_\tau(\mathbf{x}_q)\) for query rows
\Comment{label noise \(\varepsilon_i\)}
\State Draw \(n_b\in[n_{\min},n_{\max}]\) and a uniformly random background
\(\mathcal{D}_b\subseteq\mathcal{D}_c\) of \(n_b\) feature rows
\ForAll{query rows \(\mathbf{x}_q\)}
  \State If \(2^M-2\le 32\), take all \(K=2^M-2\) nonempty, nonfull masks, weighted by \(p_{\mathrm{Sh}}\) in \(\mathcal{L}_{\mathrm{coal}}\).
  Otherwise draw \(K/2\) masks from \(p_{\mathrm{Sh}}\)
  (Equation~\ref{eq:shapley_kernel_distribution}) and add their complements
  \State Evaluate \(v_{\tau}(\mathbf{x}_q,\mathbf{s})\) by
  Equation~\ref{eq:response_value_function} for \(\mathbf{s}_0=\mathbf{0}\) and
  \(\mathbf{s}_1,\ldots,\mathbf{s}_K\)
  \Comment{\(n_b(K+1)\) calls of \(f_\tau\)}
  \State If with the auxiliary term, solve the Shapley-kernel-weighted least-squares problem on
  \(\{\mathbf{s}_k\}\) with endpoints \(v_{\tau}(\mathbf{x}_q,\mathbf{0})\),
  \(f_\tau(\mathbf{x}_q)\) and \(\phi_j=0\) for \(j\in E\), giving
  \(\tilde{\boldsymbol\phi}_q\)
\EndFor
\State Standardize labels and coalition values as \((\cdot-\mu_c)/\sigma_c\), with
\(\mu_c,\sigma_c\) from the context labels, and divide \(\tilde{\boldsymbol\phi}_q\) by \(\sigma_c\)
\State \((\hat b,\hat{\boldsymbol\Phi}_q)\gets g_\omega(\mathcal{D}_c,\mathbf{X}_q)\)
\Comment{one forward pass}
\State \(\mathcal{L}\gets\mathcal{L}_{\mathrm{base}}+\lambda\mathcal{L}_{\mathrm{coal}}
+(2-\lambda)\mathcal{L}_{\mathrm{pred}}\) \Comment{Equation~\ref{eq:total_objective}}
\State If with the auxiliary term,  \(\mathcal{L}\gets\mathcal{L}+\mathbb{E}_q\|\hat{\boldsymbol\phi}_q-\tilde{\boldsymbol\phi}_q\|^2\)
\State Update \(\omega\) with AdamW on \(\nabla_\omega\mathcal{L}\), averaged over the tasks
of the batch
\end{algorithmic}
\end{algorithm}

\paragraph{Ablation models.}
The prior and loss-weight ablations
(Tables~\ref{tab:data-synthesis-self-fidelity}
and~\ref{tab:loss-weight-self-fidelity}) use XPFN-5.2M models trained
for 43.2k updates on 3.5 million tasks. They are
evaluated on one Real-40 split with at most 512 context rows, 32
background rows and a 512-mask KernelSHAP reference computed on the same model. In the ablation of three supervision paradigms, XPFN-6.2M models are trained on an identical sequence of 720k tasks (Table~\ref{tab:matched-cost}).

\paragraph{Real-40 datasets.}
\label{app:real40}
Table~\ref{tab:real40} lists the 40 datasets: 25 from OpenML
\citep{vanschoren2014openml}, six from the UCI repository, two from
scikit-learn and seven from the seaborn sample datasets. Categorical columns are taken from explicit metadata rather than
inferred from values. Each dataset is split three times at random into 70\%
training and 30\% test rows (we use seeds 20260408, 20260409 and 20260410). In the Capped setting, \texttt{analcatdata\_supreme} has a
constant target on the scored rows, so \(R^2\) is averaged over the other 39
datasets.

\paragraph{Metrics.}
For a task with query attributions \(\hat{\boldsymbol{\Phi}}_q\) and reference
\(\boldsymbol{\Phi}_q\in\mathbb{R}^{N_q\times M}\), with rows
\(\hat{\boldsymbol{\phi}}_q\) and \(\boldsymbol{\phi}_q\),
\begin{equation*}
r=\frac{1}{N_q}\sum_{q}\operatorname{corr}\bigl(\hat{\boldsymbol{\phi}}_q,\boldsymbol{\phi}_q\bigr),
\qquad
\mathrm{NRMSE}=\frac{\bigl(\frac{1}{N_qM}\sum_{q,m}(\hat\phi_{q,m}-\phi_{q,m})^2\bigr)^{1/2}}
{\operatorname{std}\bigl(\{\phi_{q,m}\}_{q,m}\bigr)},
\end{equation*}
where \(\operatorname{corr}\) is the Pearson correlation over the \(M\) features
and queries with a constant reference or estimate are skipped. \(R^2\) is computed over the
scored test rows of a task. All metrics are averaged over seeds within a
dataset and then over datasets.

\paragraph{Evaluation.}
Unless stated otherwise, all methods share the same context in evaluation (at most 2,048
rows on Real-40, 512 on XAI-Bench), 64 context rows as background
for references and post-hoc baselines, and up to 128 query rows. The Full
setting of Table~\ref{tab:real-prediction} uses the whole training split as
context and scores all test rows.
Reference attributions are exact where feasible, by TreeSHAP for tree models or by enumerating all coalitions for \(M\le 12\), and
otherwise use 4,096 sampled masks.

\begin{table}[tb]
\caption{Real-40 datasets, with rows and features after preprocessing. Cat.\ is the
number of categorical features. Capped marks datasets with more than 2{,}048 training
rows, whose context is subsampled in the Capped setting of Table~\ref{tab:real-prediction}.
\(^\ddagger\)Constant target on the scored rows of the Capped setting, where \(R^2\)
is undefined.}
\label{tab:real40}
\begin{center}
\footnotesize
\begin{tabular}{@{}llrrcc@{}}
\toprule
Dataset & Source & Rows & Features & Cat. & Capped \\
\midrule
\texttt{abalone} & UCI & 4{,}177 & 10 & -- & \checkmark \\
\texttt{ailerons} & OpenML & 13{,}750 & 40 & -- & \checkmark \\
\texttt{airfoil\_self\_noise} & UCI & 1{,}503 & 5 & -- &  \\
\texttt{analcatdata\_supreme}\(^\ddagger\) & OpenML & 4{,}052 & 7 & -- & \checkmark \\
\texttt{bank32nh} & OpenML & 8{,}192 & 32 & -- & \checkmark \\
\texttt{bank8fm} & OpenML & 8{,}192 & 8 & -- & \checkmark \\
\texttt{bodyfat} & OpenML & 252 & 14 & -- &  \\
\texttt{boston} & OpenML & 506 & 22 & -- &  \\
\texttt{california\_housing} & scikit-learn & 20{,}640 & 8 & -- & \checkmark \\
\texttt{combined\_cycle\_power\_plant} & UCI & 9{,}568 & 4 & -- & \checkmark \\
\texttt{concrete\_strength} & UCI & 1{,}030 & 8 & -- &  \\
\texttt{cps\_85\_wages} & OpenML & 534 & 23 & -- &  \\
\texttt{cpu\_act} & OpenML & 8{,}192 & 21 & -- & \checkmark \\
\texttt{cpu\_small} & OpenML & 8{,}192 & 12 & -- & \checkmark \\
\texttt{dataset\_sales} & OpenML & 10{,}738 & 14 & -- & \checkmark \\
\texttt{delta\_elevators} & OpenML & 9{,}517 & 6 & -- & \checkmark \\
\texttt{diabetes} & scikit-learn & 442 & 10 & -- &  \\
\texttt{diamonds} & OpenML & 53{,}940 & 9 & 3 & \checkmark \\
\texttt{elevators} & OpenML & 16{,}599 & 18 & -- & \checkmark \\
\texttt{flights} & seaborn & 144 & 2 & 1 &  \\
\texttt{healthexp\_life\_expectancy} & seaborn & 274 & 8 & -- &  \\
\texttt{kaggle\_bike\_sharing\_demand} & OpenML & 10{,}886 & 47 & -- & \checkmark \\
\texttt{kin8nm} & OpenML & 8{,}192 & 8 & -- & \checkmark \\
\texttt{machine\_cpu} & OpenML & 209 & 6 & -- &  \\
\texttt{mpg} & seaborn & 392 & 9 & -- &  \\
\texttt{penguins\_body\_mass} & seaborn & 342 & 11 & -- &  \\
\texttt{pol} & OpenML & 15{,}000 & 26 & -- & \checkmark \\
\texttt{pollen} & OpenML & 3{,}848 & 4 & -- & \checkmark \\
\texttt{puma8nh} & OpenML & 8{,}192 & 8 & -- & \checkmark \\
\texttt{rainfall\_bangladesh} & OpenML & 16{,}755 & 46 & -- & \checkmark \\
\texttt{space\_ga} & OpenML & 3{,}107 & 6 & -- & \checkmark \\
\texttt{stock} & OpenML & 950 & 9 & -- &  \\
\texttt{student\_performance\_por} & OpenML & 649 & 30 & 17 &  \\
\texttt{swd} & OpenML & 1{,}000 & 10 & -- &  \\
\texttt{taxis\_fare} & seaborn & 6{,}433 & 16 & -- & \checkmark \\
\texttt{tips} & seaborn & 244 & 6 & 4 &  \\
\texttt{titanic\_fare} & seaborn & 891 & 11 & 6 &  \\
\texttt{wind} & OpenML & 6{,}574 & 14 & -- & \checkmark \\
\texttt{wine\_quality\_red} & UCI & 1{,}599 & 11 & -- &  \\
\texttt{wine\_quality\_white} & UCI & 4{,}898 & 11 & -- & \checkmark \\
\bottomrule
\end{tabular}
\end{center}
\end{table}

\section{Additional Results}
\label{app:results}

\subsection{Label Quality}
\label{app:label-quality}

\begin{table}[H]
\caption{Coalition-label quality on Prior-500. Coalition NRMSE compares the labels with
the exact coalition values, and \(\boldsymbol\phi\) NRMSE and Pearson compare the Shapley
values solved from them with the exact ones. The lower rows use model predictions as labels.}
\label{tab:label-quality}
\begin{center}
\small
\begin{tabular}{@{}lccc@{}}
\toprule
Coalition-label source & Coalition NRMSE \(\downarrow\) & \(\boldsymbol\phi\) NRMSE \(\downarrow\) & \(\boldsymbol\phi\) Pearson \(\uparrow\) \\
\midrule
Generating function \(f_\tau\)         & 0.000 & 0.092 & 0.988 \\
MLP surrogate (ExplainerPFN@300k tasks)   & 0.367 & 0.380 & 0.873 \\
\midrule
XPFN-6.2M@720k tasks     & 0.374 & 0.354 & 0.900 \\
ShapPFN@720k tasks  & 0.383 & 0.384 & 0.884 \\
\bottomrule
\end{tabular}
\end{center}
\end{table}

\subsection{Error of the Explainer and of the Predictor}
\label{app:own-exact}

\begin{table}[H]
\caption{XAI-Bench Pearson \(r\) of XPFN-10M by feature correlation \(\rho\) and context size.
Own denotes the exact Shapley values of XPFN's predictions and truth those of the
generating function.}
\label{tab:own-exact}
\begin{center}
\small
\begin{tabular}{@{}lccc@{}}
\toprule
Setting & Direct vs.\ own & Own vs.\ truth & Direct vs.\ truth \\
\midrule
\(\rho=0\)   & 0.982 & 0.995 & 0.979 \\
\(\rho=0.5\) & 0.980 & 0.992 & 0.974 \\
\(\rho=0.9\) & 0.975 & 0.972 & 0.964 \\
\midrule
64 context rows  & 0.990 & 0.926 & 0.916 \\
128 context rows & 0.984 & 0.961 & 0.951 \\
256 context rows & 0.980 & 0.977 & 0.967 \\
512 context rows & 0.979 & 0.986 & 0.972 \\
\bottomrule
\end{tabular}
\end{center}
\end{table}

\subsection{Explaining External Models}
\label{app:external}

XPFN sees an external model only through its predictions on the context rows. Across
the 360 model and dataset pairs behind Table~\ref{tab:real-shap-evaluation}, the rank
correlation between fit \(R^2\) and attribution \(r\) is \(0.17\).

\subsection{Attribution along Pretraining}
\label{app:scale}

\begin{table}[H]
\caption{Direct attributions against exact Shapley values on Prior-500 and Real-40
\(R^2\) (Capped) along pretraining. ExplainerPFN returns no prediction.}
\label{tab:scale}
\begin{center}
\small
\begin{tabular}{@{}lrccc@{}}
\toprule
Run & Tasks & \(\boldsymbol\phi\) NRMSE \(\downarrow\) & Pearson \(r\) \(\uparrow\) & Real-40 \(R^2\) \(\uparrow\) \\
\midrule
XPFN-6.2M & 100k & 0.886 & 0.565 & \(-0.685\) \\
           & 200k & 0.731 & 0.697 & 0.348 \\
           & 400k & 0.562 & 0.770 & \(-0.058\) \\
           & 600k & 0.464 & 0.812 & 0.471 \\
           & 720k & 0.473 & 0.816 & 0.297 \\
\midrule
ShapPFN & 100k & 0.942 & 0.465 & \(-0.875\) \\
           & 200k & 0.927 & 0.551 & 0.126 \\
           & 400k & 0.878 & 0.695 & 0.264 \\
           & 600k & 0.848 & 0.698 & 0.370 \\
           & 720k & 0.849 & 0.601 & 0.339 \\
\midrule
ExplainerPFN & 100k & 1.017 & 0.192 & -- \\
           & 200k & 1.021 & 0.161 & -- \\
           & 300k & 1.011 & 0.133 & -- \\
\bottomrule
\end{tabular}
\end{center}
\end{table}
\subsection{Supervision Paradigms}
\label{app:supervision}

Table~\ref{tab:training-efficiency} gives the per-step cost behind
Figure~\ref{fig:training-cost}, Table~\ref{tab:matched-cost} the training cost of
the three matched runs, and Table~\ref{tab:supervision-selffid} the Real-40
self-fidelity of the two 720k-task XPFN models. At evaluation, XPFN uses one
fixed draw of column identifiers (Section~\ref{sec:architecture}). The two 720k-task
models are always evaluated with the same draw (seed 20260919), so that they
differ only in their weights.

\begin{table}[H]
\caption{Per-step pretraining cost on one GPU relative to regression pretraining (first
row in seconds), with two tables of 256 rows and 8 features, 4 coalitions and 4
background rows per query.}
\label{tab:training-efficiency}
\begin{center}
\small
\begin{tabular}{@{}lccc@{}}
\toprule
Pretraining & Data & Model & End-to-end \\
\midrule
Regression (s) & 0.097 & 0.031 & 0.128 \\
\midrule
XPFN          & \(1.130\times\) & \(1.054\times\) & \(1.112\times\) \\
ShapPFN & \(1.000\times\) & \(5.940\times\) & \(2.180\times\) \\
ExplainerPFN & \(10.702\times\) & \(0.985\times\) & \(8.380\times\) \\ %
\bottomrule
\end{tabular}
\end{center}
\end{table}

\begin{table}[H]
\caption{Training cost of the matched 720k-task models on two RTX 6000 Ada GPUs,
including on-the-fly task and label generation.}
\label{tab:matched-cost}
\begin{center}
\small
\begin{tabular}{@{}lrr@{}}
\toprule
Model & Wall-clock (h) & Tasks per hour \\
\midrule
XPFN-6.2M         & 50.5  & 14{,}300 \\
ShapPFN-6.2M         & 76.7  & 9{,}400 \\
ExplainerPFN-6.1M & \(>\)98\(^\dagger\) & 2{,}450 \\
\bottomrule
\end{tabular}
\end{center}
{\footnotesize \(^\dagger\)We estimate the full run would take about 294\,h. We stopped it at 300,000 tasks and evaluate that checkpoint.}
\end{table}

\begin{table}[H]
\caption{Real-40 prediction and self-fidelity of the matched 720k-task XPFN models
(one split per dataset).}
\label{tab:supervision-selffid}
\begin{center}
\small
\begin{tabular}{@{}lccc@{}}
\toprule
Coalition targets & \(R^2\) \(\uparrow\) & Pearson \(r\) \(\uparrow\) & NRMSE \(\downarrow\) \\
\midrule
Generating function \(f_\tau\) & 0.223 & 0.875 & 0.398 \\
Monte Carlo self-consistency   & 0.214 & 0.638 & 0.863 \\
\bottomrule
\end{tabular}
\end{center}
\end{table}

\section{Minimizers of the Pretraining Objective}
\label{app:theory}

In Equation~\ref{eq:total_objective} the empty and the full coalition enter as
finite penalties rather than as the hard constraints under which the
Shapley-kernel regression returns Shapley values \citep{lundberg2017unified}.
We show that this only affects the \emph{total} attribution, not how it is
divided among features. Intuitively, the endpoints see only \(\hat b\) and
\(\hat b+\mathbf{1}^\top\hat{\boldsymbol\phi}\), so they cannot tell how the total is
split. The split is fixed by the sampled coalitions alone, as in the
constrained problem.

Fix a task, its background \(\mathcal{D}_b\) and a query, and write \(v(\mathbf{s})\) for its coalition values
\(v_{\tau}(\mathbf{x}_q,\mathbf{s})\), with prediction target
\(v(\mathbf{1})=f_\tau(\mathbf{x}_q)\) (query targets are noise-free,
Appendix~\ref{app:prior}). Taking the expectation of
Equation~\ref{eq:total_objective} over the mask draw replaces the average over
the \(K\) sampled masks by an expectation under \(p_{\mathrm{Sh}}\) (for \(M\le 5\), the
\(p_{\mathrm{Sh}}\)-weighted sum over all enumerated masks equals it exactly, and pairing masks
with their complements keeps this marginal, since
\(p_{\mathrm{Sh}}(\mathbf{s})=p_{\mathrm{Sh}}(\mathbf{1}-\mathbf{s})\)). Consider the
resulting per-query objective
\begin{equation}
J(b,\boldsymbol\phi)=\bigl(b-v(\mathbf{0})\bigr)^2
+\lambda\,\mathbb{E}_{\mathbf{s}\sim p_{\mathrm{Sh}}}\bigl(b+\mathbf{s}^\top\boldsymbol\phi-v(\mathbf{s})\bigr)^2
+(2-\lambda)\bigl(b+\mathbf{1}^\top\boldsymbol\phi-v(\mathbf{1})\bigr)^2 .
\end{equation}

\begin{proposition}
\label{prop:optimum}
Let \(M\ge 2\) and \(\lambda\in(0,2]\). Every minimizer \((b^\ast,\boldsymbol\phi^\ast)\)
of \(J\) satisfies
\(\boldsymbol\phi^\ast=\boldsymbol\phi(v)+\delta\,\mathbf{1}_M\) for a scalar \(\delta\),
where \(\boldsymbol\phi(v)\) are the Shapley values of \(v\). Hence
\(\boldsymbol\phi^\ast\) has the same per-query Pearson correlation with any
reference and the same feature ranking as \(\boldsymbol\phi(v)\).
\end{proposition}

\begin{proof}
Write \(\boldsymbol\phi=\mathbf{u}+(t/M)\mathbf{1}\) with \(t=\mathbf{1}^\top\boldsymbol\phi\)
and \(\mathbf{1}^\top\mathbf{u}=0\).
Because \(p_{\mathrm{Sh}}\) depends on \(\mathbf{s}\) only through \(|\mathbf{s}|\),
every feature is treated alike. Hence \(\mathbb{E}[h(|\mathbf{s}|)\,\mathbf{s}]\)
is a multiple of \(\mathbf{1}\) for any function \(h\), so
\(\mathbb{E}[h(|\mathbf{s}|)\,\mathbf{s}^\top\mathbf{u}]=0\). In addition,
\(\mathbb{E}[\mathbf{s}\mathbf{s}^\top]=\alpha\mathbf{I}+\beta\mathbf{1}\mathbf{1}^\top\)
with \(\beta=\Pr(s_1=s_2=1)\) and \(\alpha=\Pr(s_1=1)-\beta=\Pr(s_1=1,s_2=0)>0\),
so \(\mathbb{E}[(\mathbf{s}^\top\mathbf{u})^2]=\alpha\|\mathbf{u}\|^2\). Since
\(b+\mathbf{s}^\top\boldsymbol\phi=(b+t|\mathbf{s}|/M)+\mathbf{s}^\top\mathbf{u}\),
the middle term of \(J\) equals
\(\lambda\,\mathbb{E}(b+t|\mathbf{s}|/M-v(\mathbf{s}))^2
+\lambda\bigl(\alpha\|\mathbf{u}\|^2-2\,\mathbf{u}^\top\mathbb{E}[v(\mathbf{s})\mathbf{s}]\bigr)\),
and the two endpoint terms contain \(b\) and \(t\) but not \(\mathbf{u}\). As \(\lambda>0\), \(\mathbf{u}\)
minimizes \(\alpha\|\mathbf{u}\|^2-2\,\mathbf{u}^\top\mathbb{E}[v(\mathbf{s})\mathbf{s}]\)
subject to \(\mathbf{1}^\top\mathbf{u}=0\), whatever \(b\) and \(t\) are. Since
\(\alpha>0\), this problem is strictly convex, and its unique solution
\(\mathbf{u}^\ast\), the zero-sum part of \(\mathbb{E}[v(\mathbf{s})\mathbf{s}]/\alpha\),
does not depend on \(\lambda\), \(b\), \(t\) or the endpoint terms.

The same separation applies when the endpoints are imposed as the constraints
\(b=v(\mathbf{0})\) and \(b+\mathbf{1}^\top\boldsymbol\phi=v(\mathbf{1})\), which fix
only \(b\) and \(t\). The solution of that constrained problem is
\(\boldsymbol\phi(v)\) \citep[Theorem~2]{lundberg2017unified}, so its zero-sum
part is also \(\mathbf{u}^\ast\). Therefore \(\boldsymbol\phi^\ast\) and
\(\boldsymbol\phi(v)\) differ only in their totals, i.e., by a multiple of
\(\mathbf{1}\). Pearson correlation and ranks are unchanged by a common shift.
\end{proof}

By efficiency, \(\delta=\bigl[(\hat y^\ast-v(\mathbf{1}))-(b^\ast-v(\mathbf{0}))\bigr]/M\)
with \(\hat y^\ast=b^\ast+\mathbf{1}^\top\boldsymbol\phi^\ast\). The shift vanishes
when the base value and the prediction are exact. Because \(\mathbf{u}\) does not
interact with \(b\), the result also holds when \(b\) is shared across queries,
with a query-specific \(\delta\). The auxiliary term of
Appendix~\ref{app:details} is not part of \(J\).

Proposition~\ref{prop:optimum} holds for one task. Over the prior, the coalition values
\(v_\tau\) are random, and the output for a query can depend on \(\tau\) only through the
context \(\mathcal{D}_c\) and the query \(\mathbf{x}_q\). Let
\(\bar v(\mathbf{s})=\mathbb{E}[v_\tau(\mathbf{x}_q,\mathbf{s})\mid\mathcal{D}_c,\mathbf{x}_q]\),
with the whole context as background.

\begin{proposition}
\label{prop:posterior}
Let \(M\ge 2\) and \(\lambda\in(0,2]\), and let \((b^\ast,\boldsymbol\phi^\ast)\) minimize
the expectation of \(J\) over the prior, the background subset and the masks among all
functions of \((\mathcal{D}_c,\mathbf{x}_q)\). Then
\(\boldsymbol\phi^\ast=\mathbb{E}[\boldsymbol\phi(v_\tau)\mid\mathcal{D}_c,\mathbf{x}_q]+\delta\,\mathbf{1}_M\)
for a scalar \(\delta\). If in addition \(\delta=0\), \(\tau\) is independent of
\(\mathbf{x}_q\) given \(\mathcal{D}_c\), and the prediction
\(\hat g(\mathbf{z})=b^\ast+\mathbf{1}^\top\boldsymbol\phi^\ast(\mathcal{D}_c,\mathbf{z})\)
equals \(\mathbb{E}[f_\tau(\mathbf{z})\mid\mathcal{D}_c]\) at every row
\(\mathbf{z}=\mathbf{s}\odot\mathbf{x}_q+(\mathbf{1}-\mathbf{s})\odot\mathbf{x}\) with
\(\mathbf{x}\) in the context, then \(\boldsymbol\phi^\ast\) equals the Shapley values of
\(\hat g\) with the context as background.
\end{proposition}

\begin{proof}
Each term of \(J\) is the square of an affine function \(a\) of \((b,\boldsymbol\phi)\) minus
a random target \(Y\), and
\(\mathbb{E}[(a-Y)^2\mid\mathcal{D}_c,\mathbf{x}_q]=(a-\mathbb{E}[Y\mid\mathcal{D}_c,\mathbf{x}_q])^2+\operatorname{Var}(Y\mid\mathcal{D}_c,\mathbf{x}_q)\).
Since \(\mathcal{D}_b\) is a uniformly random subset of the context, the conditional mean
of each coalition label is \(\bar v(\mathbf{s})\). The expected objective is therefore
\(J\) with \(v\) replaced by \(\bar v\), up to terms free of \((b,\boldsymbol\phi)\), and a
minimizer over all functions minimizes it for every \((\mathcal{D}_c,\mathbf{x}_q)\).
Proposition~\ref{prop:optimum} then gives
\(\boldsymbol\phi^\ast=\boldsymbol\phi(\bar v)+\delta\,\mathbf{1}_M\), and
\(\boldsymbol\phi(\bar v)=\mathbb{E}[\boldsymbol\phi(v_\tau)\mid\mathcal{D}_c,\mathbf{x}_q]\)
because Shapley values are linear in \(v\). For the second part, the value function of
\(\hat g\) is
\(v_{\hat g}(\mathbf{s})=\mathbb{E}_{\mathbf{x}}[\hat g(\mathbf{z})]
=\mathbb{E}_{\mathbf{x}}\mathbb{E}[f_\tau(\mathbf{z})\mid\mathcal{D}_c]
=\mathbb{E}[v_\tau(\mathbf{x}_q,\mathbf{s})\mid\mathcal{D}_c]=\bar v(\mathbf{s})\),
where the last step uses the independence of \(\tau\) and \(\mathbf{x}_q\) given
\(\mathcal{D}_c\). Hence \(\boldsymbol\phi(v_{\hat g})=\boldsymbol\phi(\bar v)=\boldsymbol\phi^\ast\).
\end{proof}

Pretraining does not enforce the last condition, since a row \(\mathbf{z}\) is never a
query. Table~\ref{tab:xai-bench-comparison} and Appendix~\ref{app:own-exact} measure the
resulting gap.

\section{Comparison with Related Methods}
\label{app:compare}

\begin{table}[H]
\caption{Amortized Shapley estimators related to XPFN.}
\label{tab:compare}
\begin{center}
\small
\begin{tabular}{@{}lccl@{}}
\toprule
Method & Across tasks & Joint prediction & Coalition labels from \\
\midrule
FastSHAP & -- & -- & a surrogate fitted to the predictor \\
ViaSHAP & -- & \checkmark & the network being trained \\
ExplainerPFN & \checkmark & -- & SHAP values of an MLP fitted per task \\
ShapPFN & \checkmark & \checkmark & masked forward passes of the TFM \\
\midrule
XPFN & \checkmark & \checkmark & the response function \(f_\tau\) of the prior \\
\bottomrule
\end{tabular}
\end{center}
\end{table}

\end{document}